\documentclass[11pt]{article}
\usepackage[preprint]{acl}
\usepackage{times}
\usepackage{latexsym}
\usepackage[T1]{fontenc}
\usepackage[utf8]{inputenc}
\usepackage{microtype}
\IfFileExists{inconsolata.sty}{\usepackage{inconsolata}}{}
\usepackage{amsmath,amssymb,amsthm}
\usepackage{graphicx}
\usepackage{booktabs}
\usepackage{float}
\floatstyle{ruled}
\newfloat{ctcalgorithm}{tbp}{loa}
\floatname{ctcalgorithm}{Algorithm}
\floatstyle{plain}
\newtheorem{theorem}{Theorem}
\newtheorem{corollary}{Corollary}
\title{Certified Frame Pruning for CTC-Based Speech and Text Recognition}
\author{
  Kang Liu \\
  Xi'an Jiaotong University \\
  \texttt{kanyo@foxmail.com}
  \And
  Suyan Li \\
  National University of Singapore \\
  \texttt{suyanli@u.nus.edu} 
}

\begin{document}
\maketitle

\begin{abstract}
In speech and text recognition with connectionist temporal classification (CTC), a decoder may read the same frame probabilities repeatedly to search for different keywords or score words from different lexicons. We study which frames can be removed while preserving these decisions. For any set of retained frames, we prove that the edit Wasserstein-1 distance between the full and compressed transcript distributions equals the decrease in expected transcript length. This identity yields a dynamic program that retains the fewest frames under a distortion budget and a fast greedy alternative whose distortion can be computed exactly. We give conditions that certify keyword decisions and lexicon winners, and bound the change in the normalized lexicon distribution. Across speech and scene text benchmarks, greedy selection removes over half the frames in aggregate and closely matches the optimal frame counts. With selective fallback or frame restoration, all evaluated keyword and lexicon decisions agree with full-frame decoding.
\end{abstract}

\section{Introduction}\label{sec:1}

Automatic speech recognition and optical character recognition widely use connectionist temporal classification (CTC) to map audio or images of text to character sequences \citep{graves-etal-2006}. At each position, or \emph{frame}, the encoder assigns probabilities to characters and a special blank symbol. CTC converts each frame-level path into text by first merging consecutive identical symbols and then removing blanks. A recording or word image typically yields many more frames than output characters. When a decoder searches the same recording for hundreds of keywords or reads the same word image under several lexicons, it processes those frames repeatedly. \emph{Can we remove frames before decoding and verify which downstream queries will still give the same answer as the full sequence?}

Blank Collapse \citep{jung-etal-2023} and pruning rules based on spike windows or symbol runs \citep{zhang-etal-2025,zhuang-etal-2026} shorten the sequence using local frame probabilities. Even when deletion preserves the greedy transcript, it can change which other transcripts are possible. Consider three frames. The outer two always emit \texttt{A}, while the middle one emits \texttt{A} with probability $0.9$ and a blank with probability $0.1$. Only the blank separates the outer symbols, so the full sequence yields \texttt{AA} with probability $0.1$. Deleting the middle frame makes the outer symbols adjacent, and the output is always \texttt{A}. The most probable text stays the same, but the probability of \texttt{AA} falls by $0.1$ and the expected transcript length decreases by $0.1$ characters.

This change in length gives a way to measure distortion across the entire transcript distribution. The \emph{edit distance} between two texts is the fewest character insertions, deletions, and substitutions needed to turn one into the other. For two transcript distributions, the edit Wasserstein-1 distance is the smallest expected edit distance over all ways of pairing their transcripts. CTC frame deletion has a simple structure under this measure. If we sample the frame symbols once and then collapse the full and retained paths, the compressed transcript is always a subsequence of the full transcript. The edit distance for this pair is therefore exactly the number of characters lost. Moreover, the expected length of each transcript can be computed from adjacent frame probabilities in its respective sequence, without enumerating possible texts.

\begin{figure*}[ht]
    \centering
    \includegraphics[width=\textwidth]{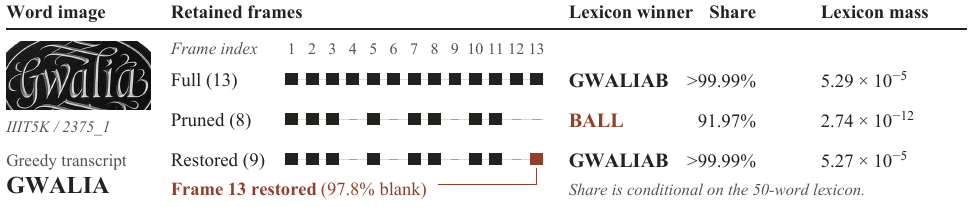}
    \caption{Lexicon decisions before pruning, after pruning, and after
    restoring one frame.}
    \label{fig:ctc-lexicon-restoration}
\end{figure*}

A small change in transcript probabilities can alter a downstream
decision. In keyword spotting, this can happen when a keyword's
probability is close to the detection threshold. In lexicon decoding,
even a word that leads by a wide margin can lose its lead.
In the IIIT5K example in Figure~\ref{fig:ctc-lexicon-restoration},
\texttt{GWALIAB} accounts for more than 99.99\% of the probability
assigned to the 50-word lexicon, yet the lexicon itself receives only
$5.29\times10^{-5}$ of the full model's total probability. A small
shift in absolute word probabilities can therefore reverse the ranking.
Pruning the sequence from 13 frames to 8 changes the lexicon winner
to \texttt{BALL}, while the greedy transcript remains \texttt{GWALIA}.
Restoring the final frame, whose blank probability is 97.8\%, brings
\texttt{GWALIAB} back into first place.

We address these questions through two main contributions.

\noindent\textbf{(i) Exact distortion and frame selection.}
    We prove that, for any set of retained frames, the edit Wasserstein-1 distance between the full and compressed transcript distributions equals the decrease in expected transcript length. From this identity, we derive a dynamic program that retains the fewest frames under a given distortion budget and a fast greedy algorithm whose actual distortion can be computed exactly for each input.

\noindent\textbf{(ii) Downstream decision guarantees.}
    We give sufficient conditions for a keyword decision or the top-ranked lexicon word to agree with full-frame decoding, and bound the total variation distance between the full and compressed distributions after normalization over the lexicon. These guarantees determine when a query can use the compressed result, when to fall back to the full frames, and, if the lexicon is known at compression time, when to restore individual frames.

\section{Related Work}\label{sec:2}

\paragraph{Frame selection and distributional distortion.}
Early CTC decoders exploited long stretches of blank predictions to build compact phone lattices \citep{chen-etal-2016-psd}. Blank Collapse showed that collapsing consecutive greedy blanks preserves the greedy transcript \citep{jung-etal-2023}. Subsequent methods retain windows around nonblank spikes \citep{zhang-etal-2025}, select one frame per repeated-label run \citep{zhuang-etal-2026}, or prune unlikely symbols within each frame \citep{shree-jupuru-2025}. CTC predictions also guide compression of intermediate speech representations for translation \citep{gaido-etal-2021-ctc} and alignment with language models \citep{dong-etal-2024,zhou-etal-2025-cjst,choi-etal-2026-comat}. To measure how deleting frames changes the output text, we build on a known property of CTC: adjacent frame probabilities determine the expected number of symbols after collapse. Prior work used such counts for $n$-gram matching \citep{shao-feng-2022}, simultaneous translation \citep{zhang-etal-2024-streamspeech}, and controlling excess emissions during adaptation \citep{zhou-xiong-2026-count}. We show that the decrease in expected length under frame deletion equals the edit Wasserstein-1 distance between transcript distributions. This identity makes it possible to select the fewest frames under a prescribed distortion budget.

\paragraph{Verifying downstream decisions.}
Speech recognizers use CTC scores to spot words in a context graph \citep{andrusenko-etal-2024}, bias recognition toward keywords detected at intermediate layers \citep{nakagome-hentschel-2025}, and search large hotword lists through shared prefixes \citep{gu-etal-2026-vish}. In OCR, CTC probabilities rank lexicon entries \citep{crnn} and provide uncertainty estimates for routing ambiguous words to dictionary correction \citep{kim-etal-2026-ocr}. Confidence can also guide computation: \citet{saon-etal-2026} use frame entropy and language-model scores to decide whether to accept a CTC draft or resume decoding. Our question is whether a particular decision survives frame deletion. We give conditions under which a keyword probability stays on the same side of its threshold or a lexicon word retains its lead, together with a bound on how much the normalized lexicon distribution can change.

\section{Transcript distortion}
\label{sec:3}

Deleting a frame can leave the most probable transcript unchanged while shifting probability between other transcripts. We measure this shift across the entire distribution using edit distance. The resulting distortion equals the \emph{decrease in expected transcript length}. For a given input, we compute the full-sequence mean once and the compressed mean from consecutive retained frames.

\subsection{Shared-path coupling}
\label{sec:3.1}

Fix an input and let $T$ be its number of frames. At frame $t$, the encoder gives a distribution $p_t$ over the nonblank alphabet $\mathcal A$ and the blank symbol $\bot$. CTC assigns probabilities to paths by drawing one symbol $A_t$ from each $p_t$, independently across frames given the input. Its collapse map $B$ first merges adjacent identical symbols and then removes blanks. The full path $A=(A_1,\ldots,A_T)$ thus gives the transcript $Y=B(A)$, whose distribution we denote by $P$.

Choose the retained positions $S=\{s_1,\ldots,s_m\}$ from the frame probabilities before drawing the path, with $s_1<\cdots<s_m$. From the same draw, form the compressed transcript
\[
  Y_S=B(A_{s_1},\ldots,A_{s_m}).
\]
For $S=\varnothing$, this is the empty string. The retained draws still have their original independent distributions, so $Y_S$ has exactly the transcript distribution induced by the retained frames, denoted by $P_S$. We call the pair $(Y,Y_S)$ the \textbf{shared-path coupling}.

\subsection{Exact distortion}
\label{sec:3.2}

The edit distance $d_{\mathrm{edit}}(u,v)$ is the minimum number of insertions, deletions, and substitutions needed to turn string $u$ into string $v$, with unit cost per edit \citep{levenshtein1966}. For distributions $P$ and $P_S$, we can pair a draw from $P$ with a draw from $P_S$ in any way that preserves each distribution. The smallest expected edit distance over these pairings is the edit Wasserstein-1 distance $W_1^{\mathrm{edit}}(P,P_S)$ \citep{peyre-cuturi}.

\begin{theorem}[Exact distortion under frame deletion]
\label{thm:1}
For every retained set $S$, the shared-path coupling attains the minimum expected edit distance, and
\begin{equation}
  W_1^{\mathrm{edit}}(P,P_S)
  =\mathbb E[|Y|]-\mathbb E[|Y_S|],
  \label{eq:1}
\end{equation}
where $|y|$ is the number of symbols in transcript $y$.
\end{theorem}

\begin{figure}[ht]
    \centering
    \includegraphics[width=\columnwidth]{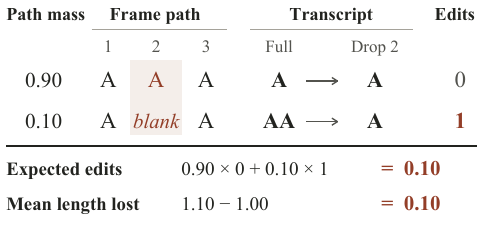}
    \caption{The two possible CTC paths and their transcripts before
    and after deleting frame~2.}
    \label{fig:ctc-blank-distortion}
\end{figure}

In Figure~\ref{fig:ctc-blank-distortion}, deleting frame~2 changes
the transcript only when that frame emits blank. This path has
probability $0.10$ and loses one character, so both the expected
edit cost and the decrease in expected length are $0.10$.

Consider the path $(\mathtt{A},\bot,\mathtt{A},\mathtt{B})$, which gives \texttt{AAB}. Deleting the blank brings the two \texttt{A}s together and gives \texttt{AB}. More generally, a \emph{run} is a maximal block of adjacent identical frame symbols. Choose the first frame of each nonblank run in the retained path. These frames lie in distinct runs of the full path, in the same order. In particular, if two retained runs share a label, a retained frame with a different label separates them in the full path as well.

Thus $Y_S$ is a subsequence of $Y$. Deleting the extra symbols costs exactly $|Y|-|Y_S|$ edits under the shared-path coupling. Conversely, each edit can shorten a string by at most one symbol, so every coupling incurs an expected cost at least as large as the difference in expected lengths. The shared-path coupling attains this lower bound. Appendix~\ref{app:coupling} gives the formal argument.

\begin{corollary}[Change in event probability]
\label{cor:1}
For any transcript event $E$, such as the occurrence of a keyword, the probability shift is bounded by the edit distortion. Equivalently, the total variation distance satisfies
\[
  \begin{aligned}
    \operatorname{TV}(P,P_S)
      &=\sup_E |P(E)-P_S(E)|\\
      &\le W_1^{\mathrm{edit}}(P,P_S).
  \end{aligned}
\]
\end{corollary}

\begin{proof}
Under the shared-path coupling, the two indicators of $E$ can differ only when the transcripts differ. Thus
\[
  \begin{aligned}
    |P(E)-P_S(E)| &\le \Pr(Y\ne Y_S)\\
                  &\le \mathbb E[d_{\mathrm{edit}}(Y,Y_S)]\\
                  &=W_1^{\mathrm{edit}}(P,P_S),
  \end{aligned}
\]
where the equality follows from Theorem~\ref{thm:1}. Taking the supremum over $E$ proves the bound.
\end{proof}

\subsection{Frame contributions}
\label{sec:3.3}

Return to the third frame in $(\mathtt{A},\bot,\mathtt{A},\mathtt{B})$. Its \texttt{A} starts a new run when it follows the blank and extends an existing run when it follows the first \texttt{A}. In general, if $i<j$ are consecutive retained positions, frame $j$ contributes a symbol exactly when it emits a nonblank $a$ and frame $i$ emits a different symbol. By independence, the probability of this contribution is
\begin{equation}
  r(i,j)=\sum_{a\in\mathcal A}p_j(a)\bigl(1-p_i(a)\bigr).
  \label{eq:2}
\end{equation}
For the sequence boundaries, introduce virtual blank frames at positions $0$ and $T+1$. Then $r(0,j)=1-p_j(\bot)$ for a real frame $j$, and $r(i,T+1)=0$. Neither endpoint counts as a retained frame.

Summing $r(t-1,t)$ over consecutive original frames gives the known full-sequence expected length \citep{shao-feng-2022,zhang-etal-2024-streamspeech}. Summing over consecutive retained frames gives the compressed mean. Writing $d(S)=W_1^{\mathrm{edit}}(P,P_S)$ and $s_0=0$, Theorem~\ref{thm:1} gives
\begin{equation}
  d(S)=\sum_{t=1}^{T}r(t-1,t)
       -\sum_{h=1}^{m}r(s_{h-1},s_h).
  \label{eq:3}
\end{equation}
Only the second sum changes with $S$. If we delete a retained frame $j$ whose current neighbors are $i$ and $k$, the two contributions through $j$ are replaced by the direct contribution from $i$ to $k$. The increase in distortion is
\begin{equation}
  \Delta_j=r(i,j)+r(j,k)-r(i,k)\ge0.
  \label{eq:4}
\end{equation}
The increment is nonnegative because further deletion yields a subsequence of the current transcript and cannot increase its expected length.

\section{Budgeted frame selection}
\label{sec:4}

Given a distortion budget $\varepsilon\ge0$, we seek a smallest retained set that meets it:
\begin{equation}
  \min_{S\subseteq\{1,\ldots,T\}} |S|
  \quad\text{subject to}\quad d(S)\le\varepsilon.
  \label{eq:5}
\end{equation}

\subsection{Jump costs}
\label{sec:4.1}

The same local calculation extends from deleting one frame to skipping a whole interval. Suppose positions $i$ and $j$ become consecutive after deletion, with $0\le i<j\le T+1$. In the full sequence, frames $i+1$ through $j$ contribute $\sum_{t=i+1}^{j}r(t-1,t)$ symbols in expectation. After the jump, only the contribution $r(i,j)$ remains. The expected loss on this interval is therefore
\begin{equation}
  c(i,j)=\sum_{t=i+1}^{j}r(t-1,t)-r(i,j).
  \label{eq:6}
\end{equation}
This is the distortion of deleting just the frames strictly between $i$ and $j$, so $c(i,j)\ge0$. Adjacent positions have zero jump cost. The virtual endpoints account for a skipped prefix or suffix.

Write the retained positions in increasing order as $s_1,\ldots,s_m$, with $s_0=0$ and $s_{m+1}=T+1$. Their successive intervals cover each real frame once, so summing their costs gives the full minus compressed expected length:
\begin{equation}
  d(S)=\sum_{h=1}^{m+1}c(s_{h-1},s_h).
  \label{eq:7}
\end{equation}
Thus a selection is an increasing path from $0$ to $T+1$. Its intermediate positions are the retained frames, and its total cost is its distortion.

\subsection{Dynamic programming}
\label{sec:4.2}

Suppose we retain exactly $m$ frames. What is the smallest distortion we can achieve? The first $m$ for which this minimum meets the budget solves Eq.~\eqref{eq:5}. A path with $m$ retained frames has $m+1$ jumps, including the final jump to $T+1$. For example, retaining only frame $j$ gives the path $0\to j\to T+1$.

Let $D_q(j)$ be the minimum cost of reaching $j$ from $0$ in exactly $q$ jumps. Set $D_0(0)=0$ and assign $+\infty$ to unreachable states. If the last jump starts at $i$, every path reaching $i$ pays the same additional cost $c(i,j)$. It therefore suffices to extend the cheapest path reaching $i$ in $q-1$ jumps. For $q\ge1$ and $1\le j\le T+1$, this gives
\begin{equation}
  D_q(j)=\min_{0\le i<j}\{D_{q-1}(i)+c(i,j)\}.
  \label{eq:8}
\end{equation}

\begin{theorem}[Minimum retained frame count]
\label{thm:2}
The minimum distortion with exactly $m$ retained frames is $D_{m+1}(T+1)$. Hence the optimal frame count is
\begin{equation}
  m^\star=\min\{m:D_{m+1}(T+1)\le\varepsilon\},
  \label{eq:9}
\end{equation}
where $m$ ranges from $0$ to $T$.
\end{theorem}

We evaluate the layers in increasing order of $q$ and backtrack through the minimizing predecessors from the first layer that reaches the endpoint within budget. Such a layer always exists because retaining all frames gives zero distortion.

With prefix sums for the interval term in Eq.~\eqref{eq:6}, preparing all jump costs takes $O(T^2|\mathcal A|)$ time. The dense dynamic program then takes $O((m^\star+1)T^2)$ time. We can also generate jumps on demand. For fixed $i$, extending a jump from $j$ to $j+1$ increases its cost by $r(i,j)+r(j,j+1)-r(i,j+1)$, which is nonnegative by Eq.~\eqref{eq:4}. We can thus stop at the first $j$ with $c(i,j)>\varepsilon$. Since every jump has nonnegative cost, any partial path exceeding the budget can be discarded.

\subsection{Backward greedy deletion}
\label{sec:4.3}

A faster alternative starts with all frames and removes the frame with the smallest current deletion cost $\Delta_j$ from Eq.~\eqref{eq:4}. Deleting $j$ changes only the costs of its surviving neighbors. We maintain the retained positions in a linked list with the two virtual endpoints and store one heap entry per real frame. A stack $R$ records the deletion order.

\begin{ctcalgorithm}[H]
\caption{Backward greedy deletion}
\label{alg:ctc-greedy}
\small
\begin{tabular}{@{}r@{\hspace{0.6em}}l@{}}
1  & $S\gets\{1,\ldots,T\}$, $d\gets0$, $R\gets$ empty stack\\
2  & Build a min-heap $Q$ of $(\Delta_j,j)$ for $j\in S$.\\
3  & \textbf{while} $Q$ is nonempty \textbf{do}\\
4  & \quad $(v,j)\gets\mathrm{ExtractMin}(Q)$\\
5  & \quad \textbf{if} $d+v>\varepsilon$ \textbf{then break}\\
6  & \quad Record the two current neighbors of $j$.\\
7  & \quad Unlink $j$ from $S$ and push $j$ onto $R$.\\
8  & \quad $d\gets d+v$\\
9  & \quad Update the key of each real neighbor in $Q$.\\
10 & \textbf{return} $(S,d,R)$
\end{tabular}
\end{ctcalgorithm}

As Figure~\ref{fig:ctc-selection-orders} illustrates, taking the
cheapest first deletion can leave greedy selection with more frames
than necessary. Consider four frames over $\{\mathtt{A},\bot\}$ with probabilities $0.20$, $0$, $0.80$, and $0.50$ of emitting $\mathtt{A}$. With budget $0.22$, Algorithm~\ref{alg:ctc-greedy} deletes frame~4 at cost $0.10$. Its cheapest next deletion would raise the total to $0.26$, so it retains three frames. Deleting frame~1 first costs $0.20$ and turns frame~2 into a leading blank, which can then be deleted for free. This leaves two frames within budget. Even the best single frame incurs distortion $0.30$, so two is optimal.

Each accepted increment is the exact change in $d(S)$. The algorithm therefore returns the actual distortion $d=d(S)\le\varepsilon$. Each deletion requires at most two new cost evaluations and a constant number of heap updates, giving $O(T|\mathcal A|+T\log T)$ time overall.

\section{Downstream guarantees}
\label{sec:5}

The same retained frames can serve many queries on an input. By Corollary~\ref{cor:1}, their actual distortion $d=d(S)$ bounds the change in the probability of every transcript event. To verify a particular decision, the decoder compares this common bound with the margin for that query.

\subsection{Keyword thresholds}
\label{sec:5.1}

Let $E_w$ be the event that keyword $w$ occurs at least once as a whole word. The full decoder declares it present if $P(E_w)\ge\tau$, for a threshold $\tau\in[0,1]$. A CTC forward pass on the retained frames gives $P_S(E_w)$. The event bound yields
\begin{equation}
  |P(E_w)-P_S(E_w)|\le d.
  \label{eq:10}
\end{equation}
The two decisions therefore agree whenever
\begin{equation}
  |P_S(E_w)-\tau|>d.
  \label{eq:11}
\end{equation}
For example, a compressed probability of $0.96$ and distortion $0.04$ give a full probability of at least $0.92$, enough to certify a positive decision at threshold $0.90$. The decoder accepts decisions that pass the check and recomputes the remaining queries on the full frames.

\subsection{Lexicon winners}
\label{sec:5.2}

Let $\mathcal L$ be a finite lexicon with at least two candidates after merging equivalent spellings under the matching rule. Each transcript then matches at most one word. Write $P(w)$ and $P_S(w)$ for the full and compressed probabilities of matching $w$, before normalization over the lexicon.

Let $w_1$ and $w_2$ be the two highest-scoring words under the retained frames, in descending order. The full score of $w_1$ can be lower by at most $d$, and the score of any competitor can be higher by at most $d$. Thus $w_1$ is the unique full-frame winner whenever
\begin{equation}
  P_S(w_1)-P_S(w_2)>2d.
  \label{eq:12}
\end{equation}
This test is available even if the lexicon arrives after compression. The decoder needs only $d$ and the two leading compressed scores to certify the winner. If the check fails, it can resolve the query on the full frames.

\subsection{Conditional lexicon scores}
\label{sec:5.3}

The margin in Eq.~\eqref{eq:12} is measured on the scale of the original transcript probabilities. On the word image in the introduction, the full model assigns only $5.29\times10^{-5}$ probability to the entire 50-word lexicon. Retaining 8 of 13 frames reduces that mass to $2.74\times10^{-12}$ and changes the winner from \texttt{GWALIAB} to \texttt{BALL}, although the greedy transcript stays \texttt{GWALIA}. Normalization preserves each ranking, but dividing by these small masses can amplify changes in the confidence assigned to a word.

Let $a=\sum_{w\in\mathcal L}P(w)$ and $b=\sum_{w\in\mathcal L}P_S(w)$. For $a,b>0$, the conditional probabilities are $P_{\mathcal L}(w)=P(w)/a$ and $P_{S,\mathcal L}(w)=P_S(w)/b$. Under the shared-path coupling, let $C$ be the probability that the two raw collapsed transcripts are identical and their common transcript matches a lexicon word. These paths contribute to the same word under both distributions.

\begin{theorem}[Conditional lexicon error]
\label{thm:lexicon}
If $a,b>0$, then
\begin{equation}
  \operatorname{TV}(P_{\mathcal L},P_{S,\mathcal L})
  \le 1-\frac{C}{\max\{a,b\}}=:u_{\mathcal L}.
  \label{eq:13}
\end{equation}
\end{theorem}

\begin{proof}
Let $C_w$ be the part of $C$ assigned to word $w$. The word events are disjoint, so $\sum_w C_w=C$, and $C_w\le\min\{P(w),P_S(w)\}$. Hence
\[
  \min\{P_{\mathcal L}(w),P_{S,\mathcal L}(w)\}
  \ge \frac{C_w}{\max\{a,b\}}.
\]
Summing over words gives overlap at least $C/\max\{a,b\}$. Total variation equals one minus the sum of the pointwise minima, giving the stated bound.
\end{proof}

For a prescribed tolerance $\delta\in[0,1]$, the test $u_{\mathcal L}\le\delta$ certifies the conditional distribution using just the three masses $a,b,C$. To certify the winner, we also use the two leading compressed scores. Each conditional word probability can change by at most $u_{\mathcal L}$, so $w_1$ retains a unique lead whenever
\begin{equation}
  P_{S,\mathcal L}(w_1)-P_{S,\mathcal L}(w_2)>2u_{\mathcal L}.
  \label{eq:14}
\end{equation}

\paragraph{Certificate computation.}
Suppose the lexicon is known at compression time. Two CTC forward passes over its prefix tree give $a$ and $b$. For $C$, consider one sampled path: each nonblank run must retain a frame, and if two successive nonblank runs share a raw label, their blank gap must also retain a frame. These conditions are necessary and sufficient to preserve every symbol in order.

A joint forward pass tracks the tree node, the last raw nonblank label, the current run type, and whether that run contains a retained frame. It discards paths that violate either condition and sums the surviving mass at accepting nodes. Summing incoming masses by label once per node gives $O(TH|\mathcal A|)$ time per retained set and $O(H|\mathcal A|)$ working space for a tree with $H$ nodes. The same updates compute the three aggregate masses for a deterministic finite-state acceptor by following its transitions and summing at its accepting states. Appendix~\ref{app:lexicon-computation} gives the recursion.

\paragraph{Frame restoration.}
Use the deletion stack $R$ from Algorithm~\ref{alg:ctc-greedy} to restore one frame at a time. For a distribution query, $\mathrm{Pass}(S,u)$ tests whether $u\le\delta$. For a winner query, it tests whether the current gap between the top two normalized scores exceeds $2u$. A restoration can change both the bound and the leading words, so each test uses the current retained set.

\begin{ctcalgorithm}[H]
\caption{Lexicon frame restoration}
\label{alg:ctc-restore}
\small
\begin{tabular}{@{}r@{\hspace{0.6em}}l@{}}
1 & Compute the full lexicon mass $a$ once.\\
2 & \textbf{if} $a=0$ \textbf{then return} all frames\\
3 & \textbf{while} $R$ is nonempty \textbf{do}\\
4 & \quad Compute $b$ and $C$ for the current $S$.\\
5 & \quad \textbf{if} $b>0$ \textbf{then}\\
6 & \qquad $u\gets 1-C/\max\{a,b\}$\\
7 & \qquad \textbf{if} $\mathrm{Pass}(S,u)$ \textbf{then return} $S$\\
8 & \quad Pop $j$ from $R$ and restore $j$ to $S$.\\
9 & \textbf{return} $S$
\end{tabular}
\end{ctcalgorithm}

If $a=0$, the conditional distribution is undefined and a word-only decoder uses its full-frame tie rule. Otherwise, at most $T-|S|$ restorations are needed from the initial set $S$. If all frames are restored, $a=b=C>0$, the conditional error is zero, and the full decoder resolves any tie. On the word image above, restoring frame~13 alone recovers \texttt{GWALIAB}.

\section{Experiments}
\label{sec:6}

We evaluate our framework across frozen scene text and speech encoders to answer three questions: (1) how many frames can be removed under a fixed distortion budget, and how close greedy selection comes to exact DP (Section~\ref{sec:6.2}); (2) how effectively our certificates detect and eliminate downstream decision flips in keyword spotting and lexicon recognition (Section~\ref{sec:6.3}); and (3) under what query workloads compression reduces decoding time after accounting for selection and fallback costs (Section~\ref{sec:6.4}).

\subsection{Experimental setup}
\label{sec:6.1}

\paragraph{Data and encoders.}
For scene text recognition, we evaluate the frozen English PP-OCRv3
encoder \citep{ppocrv3} on all 3,000 IIIT5K test images \citep{iiit5k}
and on 4,248 images from five further benchmarks. We use the standard
evaluation splits \citep{baek2019,openocrdata} for SVT \citep{svt},
IC13-857 \citep{ic13}, IC15-1811 \citep{ic15}, SVTP \citep{svtp},
and CUTE80 \citep{cute80}. We also evaluate OpenCV CRNN
\citep{crnn,opencvcrnn} on the same SVT and CUTE80 crops.
For speech, we use a frozen, quantized wav2vec~2.0 encoder
\citep{wav2vec2,wav2vec2checkpoint}. We search for the same 107
prespecified keywords in each of 120 LibriSpeech \textit{test-clean}
and 132 \textit{test-other} recordings \citep{librispeech}. On
Speech Commands v0.02 \citep{speechcommands}, we search for ten target
words in all 4,890 recordings of the official ten-command test set.

\paragraph{Frame selection.}
All methods use the same frame posteriors. We set the per-input
distortion budget to $\varepsilon=0.05$, allowing deletion to shorten
the expected transcript by at most $0.05$ symbols. We calibrate
Blank Collapse \citep{jung-etal-2023}, Spike Window Decoding (SWD)
\citep{zhang-etal-2025}, and the original-frame variant of Keep-Only-One
(KOO) \citep{zhuang-etal-2026} separately on each input. For each method,
we use Eq.~\eqref{eq:3} to evaluate its candidate sets and take the
smallest one within budget. The full sequence is always feasible.

We also compare four static rankings computed once on the full sequence. Three start with representative frames preserving the greedy transcript, then add frames in descending order of posterior entropy, nonblank probability, or single-frame deletion cost. The fourth starts empty and uses the same cost. \emph{Best static} takes the smallest feasible set across the four rankings per input. Backward greedy updates neighboring costs after each removal (Section~\ref{sec:4.3}), while exact dynamic programming (DP) gives the minimum feasible count (Section~\ref{sec:4.2}). Appendix~\ref{app:setup} gives baseline parameters and sampling details.

\subsection{Frame removal}
\label{sec:6.2}

\begin{table*}[t]
\centering
\small
\setlength{\tabcolsep}{5pt}
\begin{tabular}{@{}lrrrrrr@{}}
\toprule
Test set and encoder &
\shortstack[r]{Blank\\Collapse} & SWD &
\shortstack[r]{KOO\\(original frames)} &
\shortstack[r]{Best\\static} &
\shortstack[r]{Backward\\greedy} &
\shortstack[r]{Exact\\DP} \\
\midrule
IIIT5K, PP-OCRv3                       & 41.90 & 52.37 & 26.20 & 63.70 & 63.80 & 63.80 \\
Five other OCR test sets, PP-OCRv3     & 40.46 & 52.08 & 26.27 & 60.96 & 61.26 & 61.27 \\
SVT and CUTE80, OpenCV CRNN            & 51.81 & 59.94 & 44.14 & 69.14 & 69.42 & 69.43 \\
LibriSpeech \textit{test-clean} subset & 38.65 & 33.22 & 11.52 & 65.58 & 65.96 & 65.97 \\
LibriSpeech \textit{test-other} subset & 33.77 & 22.29 &  0.27 & 50.12 & 51.15 & 51.17 \\
Speech Commands, ten-command test set  & 62.09 & 56.38 & 14.56 & 66.14 & 66.22 & 66.22 \\
\bottomrule
\end{tabular}
\caption{Frames removed (\%) at a per-input distortion budget of $0.05$.
Each rate divides the total number of deleted frames by the total
number of input frames.}
\label{tab:1}
\end{table*}

Across the six settings in Table~\ref{tab:1}, backward greedy removes
51.15\%--69.42\% of frames and comes within 0.02 percentage points
of exact DP at the reported precision. On the five pooled OCR splits,
it attains the minimum on 4,244 of 4,248 images and retains one extra
frame on each of the other four. On Speech Commands, greedy and DP
both remove 66.22\% after rounding, although greedy retains one extra
frame on each of 19 recordings. The same test set also illustrates
why the budget is imposed per input. For 439 recordings, meeting the
budget requires keeping all 49 frames.

On the five pooled OCR splits, an expanded window/run baseline removes
57.63\% of frames. Starting from greedy-transcript representatives and
ranking the remaining frames once by their individual deletion costs
removes 60.91\%. Choosing the best of all four static rules per image
brings this to 60.96\%. Backward greedy removes 61.26\%, retaining
only four more frames than exact DP out of 69,619 input frames.
Appendix~\ref{app:budgets} reports per-split results and compares
five budgets from $0.01$ to $0.25$.

\subsection{Decision agreement}
\label{sec:6.3}

\paragraph{Keyword spotting.}
We declare a keyword present when its probability of occurring as a
whole word reaches $0.90$. We accept the compressed decision if it
passes Eq.~\eqref{eq:11} and otherwise recompute the query on the
full frames. Across 75,864 queries, 298 required fallback (0.39\%).
These included all 61 decisions that deletion would have changed
(Table~\ref{tab:2}). Agreement is measured against the full-frame
model. On Speech Commands, certification therefore preserves its
misses as well as its detections. At this threshold, the full-frame
model detected 943 of 4,074 labeled target occurrences, giving
23.15\% recall.

\begin{table}[t]
\centering
\small
\setlength{\tabcolsep}{3pt}
\begin{tabular}{@{}lrrrr@{}}
\toprule
Test set & Queries & \shortstack[r]{Raw\\flips} &
\shortstack[r]{Full-frame\\fallbacks} &
\shortstack[r]{Final\\flips} \\
\midrule
LS \textit{test-clean} & 12,840 &  2 &  20 & 0 \\
LS \textit{test-other} & 14,124 &  1 &  88 & 0 \\
Speech Commands        & 48,900 & 58 & 190 & 0 \\
\midrule
Total                  & 75,864 & 61 & 298 & 0 \\
\bottomrule
\end{tabular}
\caption{Keyword decisions relative to full-frame decoding.
Raw and final flips count disagreements before and after fallback.
LS denotes LibriSpeech.}
\label{tab:2}
\end{table}

\paragraph{Lexicon recognition.}
Each IIIT5K image uses its official 50-word lexicon. For SVT, we use
647 annotated word crops and their corresponding scene lexicons,
which contain 37--64 words after deduplication. If the top word fails
the margin test in Eq.~\eqref{eq:14}, we restore frames in reverse
deletion order and repeat the test. On IIIT5K, initial pruning changed
three winners, while 30 images required additional frames to certify
the winner (Table~\ref{tab:lexicon-repair}). One SVT crop illustrates
the repair. OpenCV CRNN selected \texttt{HOSPITAL} using all 24 frames
and \texttt{HOTEL} using the seven initially retained frames. Restoring
three frames recovered and certified \texttt{HOSPITAL}.

\begin{table}[t]
\centering
\footnotesize
\setlength{\tabcolsep}{2pt}
\begin{tabular}{@{}lrrrr@{}}
\toprule
Test set and encoder & \shortstack[r]{Raw\\flips} &
\shortstack[r]{Images\\repaired} &
\shortstack[r]{Frames\\restored} &
\shortstack[r]{Frames\\removed (\%)} \\
\midrule
IIIT5K, PP-OCRv3 & 3 & 30 & 91 & 63.61 \\
SVT, PP-OCRv3    & 2 &  5 & 21 & 66.72 \\
SVT, OpenCV CRNN & 4 &  8 & 30 & 71.56 \\
\bottomrule
\end{tabular}
\caption{Lexicon winner certification. All final winners agree with
full-frame decoding. Removal rates are measured after restoration.}
\label{tab:lexicon-repair}
\end{table}

On IIIT5K, we also use Eq.~\eqref{eq:13} to certify that the total
variation distance between the full and compressed conditional lexicon
distributions is at most $0.05$. The certificate flagged 154 of the
3,000 images for frame restoration. Before restoration, only four of
these images exceeded the tolerance. The other 150 already met it but
accounted for 606 of the 612 frames restored. Across the full test set,
restoration reduced the frame-removal rate from 63.80\% to 62.53\%.
Appendix~\ref{app:decisions} gives further restoration results and a
keyword threshold sweep.

\subsection{Decoding time}
\label{sec:6.4}

\paragraph{Repeated keyword queries.}
We time all 12,840 LibriSpeech \textit{test-clean} queries on one CPU
core, starting from precomputed posteriors. Both methods use the same
exact batched decoder. Each keyword is queried once per recording,
with the 107 keywords arriving in one, four, or eight batches. Timings
include query preparation, decoding, certification, and fallback.
We report the median paired speedup over 51 interleaved trials.

Including one round of frame selection per recording gives speedups of
$0.87\times$, $1.07\times$, and $1.22\times$ for one, four, and eight
batches, respectively. Full-frame decoding is faster when all keywords
arrive together. With eight batches, reusing the selected frames reduces
median time for all queries from 17.04 to 14.06\,ms, including selection.
When the retained indices and their distortion are already stored,
online speedups range from $2.53\times$ to $2.82\times$.

\paragraph{Single-pass decoding.}
Encoding dominates end-to-end time for a single lightweight beam search.
Full-frame decoding and greedy pruning take 1.866 and 1.873\,s,
respectively, on 256 word images, and 12.145 and 12.172\,s on 24 short
recordings.

With an external trigram language model \citep{pyctcdecode,kenlm,ls-lm},
we evaluate beam-search agreement empirically. The decision certificates
in Section~\ref{sec:5} apply to keyword and finite-lexicon queries
scored with exact CTC probabilities. On the 120 LibriSpeech
\textit{test-clean} recordings, greedy pruning changed the top transcript
on 0, 0, 2, and 4 recordings at language-model weights 0, 0.2, 0.5,
and 0.8, respectively. At the default weight of 0.5, pruning and beam
search together gave a $1.54\times$ speedup over full-frame beam search
from the same precomputed posteriors. Word error rate was 7.65\% with
full frames and 7.71\% after pruning. Appendices~\ref{app:batch}--%
\ref{app:lm} give the timing protocols and full weight-sweep results.

\section{Conclusion and Discussion}\label{sec:7}

We have shown that deleting CTC frames changes the transcript distribution by an edit Wasserstein-1 distance equal to the decrease in expected transcript length. The underlying principle applies more broadly to random strings. Whenever two strings can be coupled so that the compressed string is always a subsequence of the original, the difference in their expected lengths is the minimum achievable expected edit cost. For CTC, this cost can be computed directly from the posteriors of consecutive retained frames. We can therefore select frames under a distortion budget and verify the actual distortion of each compressed sequence.

Different queries can use the same compressed posteriors and still differ in their sensitivity to distortion. For a keyword probability far from the threshold, the distributional bound suffices to certify the decision. When the model assigns little probability to an entire lexicon, even a small distortion can reverse the winning word. Two directions merit further study. The first is to certify decisions under external language model rescoring and beam search, so that a decoder can determine when to accept the top hypothesis from compressed frames. The second is to quantify the cost of streaming selection. Given only the current frame and limited lookahead, how many more frames must be retained than in the offline optimum?

\section*{Limitations}

\paragraph{Offline selection and posterior access.}
Our selection algorithms in Section~\ref{sec:4} operate offline on the full sequence of encoder posteriors; extending them to low-latency streaming recognition with limited lookahead remains open. In addition, full-frame fallback for borderline queries requires on-demand access to the original posteriors, and compression-time lexicon restoration requires knowing the target lexicon in advance.

\paragraph{Scope of decision guarantees.}
The certificates in Section~\ref{sec:5} guarantee agreement with the full-frame model rather than ground-truth accuracy, and therefore preserve any recognition errors or missed detections made by the frozen encoder. Furthermore, these guarantees apply to keyword thresholds and finite-lexicon scoring under exact CTC probabilities, whereas finite-width beam search with an external language model falls outside these top-hypothesis bounds (Section~\ref{sec:6.4}).

\begingroup
\setlength{\emergencystretch}{0.6em}
\bibliography{ref}
\endgroup
\appendix

\section{Distortion and frame selection}
\label{app:a}

\subsection{Shared-path coupling}
\label{app:coupling}

\begin{proof}[Proof of Theorem~\ref{thm:1}]
Fix a frame path $x=(x_1,\ldots,x_T)$ and a retained set $S$. Write
$x_S$ for the path restricted to $S$, in the original order. The CTC
collapse map $B$ emits one symbol for each maximal run of identical
nonblank symbols.

Choose the first frame of each nonblank run of $x_S$ and locate it in
$x$. Its full-path run has the same label. Two representatives with
different labels lie in different full-path runs. If two representatives
from distinct retained runs have the same label, a retained frame with a
different symbol separates them. That frame also separates them in $x$.
The representatives therefore identify distinct full-path runs in their
original order. This embeds $B(x_S)$ as a subsequence of $B(x)$,
including the empty string when $S=\varnothing$.

Now draw the full path once. Its retained frames have the product
distribution of the compressed decoder, so the resulting pair
$(Y,Y_S)$ has marginals $P$ and $P_S$. The embedding transforms $Y$
into $Y_S$ using $|Y|-|Y_S|$ deletions. Conversely, each edit can
shorten a string by at most one symbol. Hence under any coupling
$(U,V)$ of the same marginals,
\[
\begin{aligned}
 \mathbb E[d_{\mathrm{edit}}(U,V)]
 &\ge \mathbb E[|U|]-\mathbb E[|V|]\\
 &=\mathbb E[|Y|]-\mathbb E[|Y_S|].
\end{aligned}
\]
The shared-path coupling attains this lower bound, which proves
Eq.~\eqref{eq:1}.
\end{proof}

\begin{proof}[Proof of Corollary~\ref{cor:1}]
For any transcript event $E$, its two membership indicators can differ
only when $Y\ne Y_S$. Distinct strings are at least one edit apart, so
\[
\begin{aligned}
 |P(E)-P_S(E)|
 &\le \Pr(Y\ne Y_S)\\
 &\le \mathbb E[d_{\mathrm{edit}}(Y,Y_S)]\\
 &= W_1^{\mathrm{edit}}(P,P_S).
\end{aligned}
\]
The equality follows from Theorem~\ref{thm:1}. Taking the supremum
over $E$ gives the total variation bound.
\end{proof}

\subsection{Frame contributions}
\label{app:expected-length}

Let $s_1<\cdots<s_m$ be the retained positions and set $s_0=0$ and
$A_0=\bot$. Each nonblank run contributes exactly once, at its first
frame. Thus
\[
 |Y_S|=\sum_{h=1}^{m}
 \mathbf{1}\{A_{s_h}\ne\bot,\ A_{s_h}\ne A_{s_{h-1}}\}.
\]
For $h=1$, the expected contribution is $1-p_{s_1}(\bot)$. For later
frames, sum over the nonblank symbol at $s_h$. Independence of the two
frame draws gives the expectation $r(s_{h-1},s_h)$ in Eq.~\eqref{eq:2}.
Summing over retained positions gives $\mathbb E[|Y_S|]$. Taking every
frame gives $\mathbb E[|Y|]$, so their difference yields Eq.~\eqref{eq:3}.
When $S=\varnothing$, the compressed sum is zero.

As in Section~\ref{sec:3.3}, set $A_{T+1}=\bot$ so that
$r(i,T+1)=0$. If $i$ and $k$ are the current neighbors of a real
frame $j$, deleting $j$ replaces $r(i,j)+r(j,k)$ by $r(i,k)$.
Their difference is the increase in distortion in Eq.~\eqref{eq:4}.
The same run embedding applied to the current path gives
$|Y_{S\setminus\{j\}}|\le |Y_S|$ for every draw, so the increase is
nonnegative. The virtual endpoints cover deletion of the first, last,
or only retained frame.

\subsection{Budgeted frame selection}
\label{app:selection}

\begin{proof}[Proof of Theorem~\ref{thm:2}]
A path from $0$ through $m$ retained positions to $T+1$ has $m+1$
jumps. Summing Eq.~\eqref{eq:6} over those jumps counts every
full-frame contribution once and subtracts the contributions of
consecutive retained positions. The virtual endpoint contributes
zero. Thus each path has cost $d(S)$ as in Eq.~\eqref{eq:7}, also
when the single jump $(0,T+1)$ skips every frame.

For zero jumps, only the origin is reachable, at cost zero. Every
path reaching $j$ in $q\ge1$ jumps has a last jump $(i,j)$ after a
prefix of $q-1$ jumps ending at $i$. The cheapest such prefix costs
$D_{q-1}(i)$, and appending the last jump adds $c(i,j)$ for every
prefix. Minimizing over $i<j$ proves Eq.~\eqref{eq:8} by induction.
Consequently $D_{m+1}(T+1)$ is the minimum distortion for exactly
$m$ retained frames. The first $m$ meeting the budget solves
Eq.~\eqref{eq:5}. Backtracking through any minimizing predecessors
recovers an optimal set, including when there are ties.
\end{proof}

\paragraph{Pruning the search.}
Every jump cost is nonnegative because deleting its interior can
only shorten the transcript. For a fixed start $i$, increasing the
endpoint by one changes the cost by
\[
\begin{aligned}
 &c(i,j+1)-c(i,j)\\
 &\qquad = r(i,j)+r(j,j+1)-r(i,j+1) \ge 0,
\end{aligned}
\]
by Eq.~\eqref{eq:4}. The scan from $i$ can stop at the first endpoint
over budget. A partial path over budget can also be discarded. If
another path to the same position uses no more jumps at no greater
cost, it can take the same remaining suffix and is at least as good
for the minimum-frame objective. With prefix sums for the interval
terms, preparing all jump costs takes $O(T^2|\mathcal A|)$ time.
The dense recurrence through the first feasible count $m^\star$
then takes $O((m^\star+1)T^2)$ time.

\paragraph{Backward greedy deletion.}
Algorithm~\ref{alg:ctc-greedy} starts at zero distortion. Each
accepted deletion adds the exact increase in Eq.~\eqref{eq:4}, so the
running sum equals $d(S)$ at every step. A linked list identifies the
two surviving neighbors. Recomputing their costs takes
$O(|\mathcal A|)$ time and requires at most two heap updates.
Including initialization, the algorithm takes
$O(T|\mathcal A|+T\log T)$ time and $O(T)$ auxiliary storage.

\begin{figure}[t]
    \centering
    \includegraphics[width=\columnwidth]{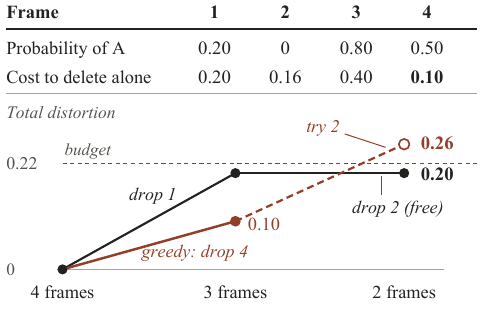}
    \caption{Greedy deletion retains three frames at budget $0.22$.
    The open point marks its rejected second deletion.}
    \label{fig:ctc-selection-orders}
\end{figure}

Figure~\ref{fig:ctc-selection-orders} shows why this exact accounting
still leaves room for a smaller feasible set. In the four-frame
example of Section~\ref{sec:4.3}, greedy deletion drops frame~4 first
at cost $0.10$. Its cheapest second deletion would
raise the total to $0.26$, above the budget of $0.22$. Dropping frame~1
first costs $0.20$ and leaves frame~2 as a leading blank, so dropping
frame~2 adds zero cost. This retains two frames. The best single
frame incurs distortion $0.30$, proving that two frames are necessary.

\section{Downstream guarantees}
\label{app:decision-proofs}
\label{app:b}

\subsection{Keyword thresholds}
\label{app:keyword-forward}

Let $E_w$ be the event that keyword $w$ occurs at least once as a
complete word, and let $d=W_1^{\mathrm{edit}}(P,P_S)$ be the actual
distortion of the retained set $S$. By Corollary~\ref{cor:1}, the
full-frame probability $P(E_w)$ lies in
$[P_S(E_w)-d,P_S(E_w)+d]\cap[0,1]$. If the compressed probability
is more than $d$ from the decision threshold $\tau$, the interval
lies on one side of $\tau$. This gives the check in
Eq.~\eqref{eq:11}. The decoder uses the full frames whenever the check
fails, including when the distance to the threshold equals $d$.

\paragraph{Forward states.}
Write the keyword as $w=w_1\cdots w_L$, where $L\ge1$ and each $w_j$
is a letter. Let $\sigma$ be the model's word separator and set
$w_0=\sigma$. The beginning and end of the input are word boundaries.
Process either the full sequence or the retained sequence one frame at
a time. Let $\eta$ be the mass of paths that have already emitted a
complete occurrence followed by a separator. This mass stays accepted
even if the keyword occurs again.

Among the remaining paths, $B_j$ and $N_j$ are the masses for which
the current word is exactly the first $j$ letters of $w$ and the last
frame was blank or nonblank, respectively, for $0\le j\le L$. For $j=0$ the current word
is empty, and a preceding nonblank is the separator. Once the current word ceases to be a prefix of $w$, appending
letters cannot complete a match. The next separator starts a new word
on that path, so this mass need not be stored separately. Initialize $B_0=1$ and all other masses to zero.

\paragraph{Frame updates.}
Write $p$ for the current frame distribution and use a prime for the
updated mass. For $1\le j\le L$,
\[
\begin{aligned}
 B'_j &= p(\bot)(B_j+N_j),\\
 N'_j &= p(w_j)\bigl(N_j+B_{j-1}\\
      &\hspace{3.1em}+\mathbf{1}\{w_j\ne w_{j-1}\}N_{j-1}\bigr).
\end{aligned}
\]
The $N_j$ term continues the same raw CTC run. A new letter can extend
a prefix ending in that same letter only after a blank. Let
$F=B_L+N_L$ be the mass of complete matches awaiting a right boundary.
A separator accepts these matches and starts a fresh word on every
other path with no previous hit. Thus
\[
\begin{aligned}
 \eta' &= \eta+p(\sigma)F,\\
 B'_0 &= p(\bot)(B_0+N_0),\\
 N'_0 &= p(\sigma)(1-\eta-F).
\end{aligned}
\]
The last update includes paths whose current word had already ceased
to be a keyword prefix. After the final frame, the occurrence
probability is $\eta+B_L+N_L$. The recursion takes $O(L)$ time per
frame and $O(L)$ working memory for one query. The batched decoder
applies the same updates across keywords.

\subsection{Lexicon winners}

Let $w_1$ and $w_2$ be the two highest-scoring words in the compressed
lexicon, in descending order. Merge equivalent spellings under the
matching rule so that candidates define disjoint events. For any
competitor $v\ne w_1$, the event bound applied to the two
unnormalized scores gives
\[
\begin{aligned}
 P(w_1)-P(v)
 &\ge P_S(w_1)-P_S(v)-2d\\
 &\ge P_S(w_1)-P_S(w_2)-2d .
\end{aligned}
\]
A positive margin certifies the same unique winner on the full frames,
as in Eq.~\eqref{eq:12}.

\subsection{Conditional lexicon scores}

Let $g(y)$ denote the canonical word matched by raw transcript $y$,
with a separate rejection value for transcripts outside the lexicon
$\mathcal L$. For each $w\in\mathcal L$, the shared-path coupling
assigns mass $C_w=\Pr\{Y=Y_S,\ g(Y)=w\}$ to exact agreement on a
transcript matching $w$. Write $C=\sum_w C_w$. Let $a=\sum_{w\in\mathcal L}P(w)$ and
$b=\sum_{w\in\mathcal L}P_S(w)$ be the full and compressed lexicon
masses. When $a,b>0$,
$C_w/\max\{a,b\}$ is a lower bound on the conditional mass of $w$
under either distribution. Summing over $w$ lower-bounds their
overlap. Its complement $u_{\mathcal L}=1-C/\max\{a,b\}$ therefore
bounds conditional total variation (Theorem~\ref{thm:lexicon}).
Applying the preceding margin argument to the normalized scores with
$u_{\mathcal L}$ in place of $d$ yields Eq.~\eqref{eq:14}.

\paragraph{A rare lexicon.}
The conditional bound can be sharp even for arbitrarily small
distortion. Let the first frame always emit \texttt{A}. The second
emits \texttt{A} with probability $1-\rho$ and \texttt{B} with
probability $\rho$, where $0<\rho<1$. Delete the first frame. The
two transcripts agree on \texttt{A} with probability $1-\rho$.
Otherwise the full transcript is \texttt{AB} and the compressed
transcript is \texttt{B}, giving distortion $d=\rho$. For the
lexicon $\{\texttt{AB},\texttt{B}\}$, the two membership masses
are $a=b=\rho$, but the conditional distributions are concentrated
on different words. Here $C=0$ and both the conditional total
variation and its bound equal one.

\subsection{Certificate computation}
\label{app:lexicon-computation}

Store the lexicon in a prefix tree with root $h_0$ and $H$ nodes.
A node is accepting if its prefix is a complete word. It may still
have children when that word is a prefix of another candidate. Let $q(h,x)$ be the child
reached by emitting raw nonblank label $x$ at node $h$. Apply case
normalization on this edge and discard transitions to missing children.
For the CTC repeat check, adjacent raw labels \texttt{a} and
\texttt{A} emit two symbols even when both take uppercase tree edges.

\paragraph{Membership masses.}
Start at $h_0$ with a virtual previous blank. Track the current node
and the last raw frame label. A blank stays at the same node. A
nonblank $x$ also stays if the previous frame emitted $x$, and
otherwise advances to $q(h,x)$. Multiply the source mass by the
frame probability of each draw. The mass at an accepting node after
the final frame is that word's score. Summing over accepting nodes
gives $a$ on the full sequence and $b$ on the retained sequence.
The value of $a$ can be reused throughout restoration.

\paragraph{Agreement states.}
To compute $C$, consider the runs of identical raw labels on one
sampled path. Each nonblank run must contain a retained frame.
Whenever successive nonblank runs have the same label, their
intervening blank run must also contain a retained frame. Losing a
nonblank run removes an output symbol, and losing a required
separator merges two symbols. If both conditions hold, all output
symbols survive in order. Leading and trailing blank runs impose no
condition.

Track the mass $I$ of paths that have drawn only blanks so far.
For a node $h$ and the most recent raw nonblank label $c$, maintain
two kinds of masses.
\begin{itemize}
\item $R_j(h,c)$ ends in a run of $c$. The flag $j\in\{0,1\}$
records whether that run already contains a retained frame.
\item $B_j(h,c)$ ends in a blank run after a represented run of $c$.
Here $j$ records whether the blank run contains a retained frame.
\end{itemize}
Earlier runs satisfy every condition that is already determined.
Initially $I=1$ and all other masses are zero.

\paragraph{Agreement updates.}
At frame $t$, put $s=\mathbf{1}\{t\in S\}$ and initialize the next
layer to zero. For a blank draw, multiply each contribution by
$p_t(\bot)$. The leading mass stays in $I$, $R_1(h,c)$ enters
$B_s(h,c)$, and $B_j(h,c)$ enters $B_{\max(j,s)}(h,c)$. Mass in
$R_0(h,c)$ expires on a blank draw because its run ended without
a retained frame.

For a nonblank draw $x$, $R_j(h,x)$ contributes
$p_t(x)R_j(h,x)$ to $R_{\max(j,s)}(h,x)$ in the new layer.
All other surviving contributions start a new run of $x$. Their combined
source mass at $h$ is
\[
\begin{aligned}
 G_h(x)={}&\mathbf{1}\{h=h_0\}I+\sum_c B_1(h,c)\\
          &+\sum_{c\ne x}\bigl(R_1(h,c)+B_0(h,c)\bigr),
\end{aligned}
\]
where $c$ ranges over the raw nonblank alphabet $\mathcal A$.
Add $p_t(x)G_h(x)$ to $R_s(q(h,x),x)$ if that child exists.
In particular, a path in $B_0(h,x)$ cannot start another run of
$x$ because the blank separator would be lost. After the last
frame, sum $R_1(h,c)+B_0(h,c)+B_1(h,c)$ over accepting nodes $h$
and labels $c$. Add $I$ if the root accepts the empty transcript.
This gives exactly the agreement mass $C$.

For a fixed node $h$, a sum over all labels and prefix and suffix
sums for the exclusions $c\ne x$ give all $G_h(x)$ in
$O(|\mathcal A|)$ time. With constant-time tree transitions,
computing $a,b,C$ for one retained set takes $O(TH|\mathcal A|)$
time and $O(H|\mathcal A|)$ working space using two layers. The same
recursion gives aggregate acceptance and agreement masses for a
deterministic finite-state acceptor with $H$ states. We checked the
grouped recursion against explicit path enumeration and the
full/retained-label recursion used in the experiments. For each
$T=0,\ldots,6$, we used three nonblank labels, a blank, two randomly
generated four-state deterministic acceptors, and every retained set.
Across the 254 cases, the maximum absolute difference in agreement
mass was below $5.0\times10^{-16}$ in double precision.

\subsection{Frame restoration}

Algorithm~\ref{alg:ctc-restore} checks each restored set in reverse
deletion order. If $a=0$, the full conditional distribution is
undefined and a winner query uses the full decoder's tie rule. If
$a>0$ and $b=0$, another frame is needed before the conditional
check can be applied. Starting from $S$, at most $T-|S|$ restorations
reach all frames. Then $a=b=C>0$, the conditional error is zero,
and the full-frame rule resolves any tie for first place.

A three-frame example shows why each restored set is checked again.
Let frames 1 and 3 always emit \texttt{A}, and let frame 2 emit
\texttt{A} or \texttt{B} with equal probability. For the lexicon
$\{\texttt{A},\texttt{AB}\}$, only the full transcript \texttt{A}
is accepted, so $a=1/2$. With $S=\{2\}$, both conditional
distributions concentrate on \texttt{A} and $b=C=1/2$. Restoring
frame 1 makes the compressed transcript equally likely to be
\texttt{A} or \texttt{AB}, giving $b=1$ and $C=1/2$. The actual
conditional error and its bound both rise to $1/2$. Restoring frame
3 brings both back to zero.

\section{Supplementary experiments}
\label{app:experiments}

\subsection{Experimental setup}
\label{app:setup}

\paragraph{Scene text images.}
We use the standard word-image splits \citep{baek2019,openocrdata}
for IIIT5K \citep{iiit5k}, SVT \citep{svt}, IC13-857 \citep{ic13},
IC15-1811 \citep{ic15}, SVTP \citep{svtp}, and CUTE80 \citep{cute80}.
The frozen English PP-OCRv3 encoder \citep{ppocrv3} resizes each crop
to a height of 48 pixels, preserves its aspect ratio, and pads its width
to the encoder stride. OpenCV CRNN \citep{crnn,opencvcrnn} uses a
different alphabet and takes a $100\times32$ grayscale image. Both
encoders receive the same source crops on SVT and CUTE80 for the frame
removal comparison. For lexicon recognition on SVT, we crop the
annotated word boxes directly from the original scenes to recover each
box's scene lexicon. These crops can yield different posteriors from
the distributed crops used for frame removal.

\paragraph{Speech recordings.}
We use a frozen, quantized wav2vec~2.0 encoder
\citep{wav2vec2,wav2vec2checkpoint}. For the LibriSpeech \textit{test-clean} subset
\citep{librispeech}, we take three recordings of
duration $2$--$8$~s from each of 40 eligible speakers, giving 120
recordings. We exclude speaker 1272, used in a preliminary check.
For \textit{test-other}, each of 33 speakers contributes two recordings
in $[2,8]$~s and two in $(8,16]$~s, giving 132 recordings. Within
each speaker and duration band, we sort utterance identifiers by the
SHA-256 digest of the ASCII string
\texttt{seed}\verb!|!\texttt{utterance-id} and take the lowest ranks.
The seeds are \texttt{ctc-multi-20261130} for \textit{test-clean} and
\texttt{ctc-test-other-v1-20261130} for \textit{test-other}.

\paragraph{Keyword queries.}
The 4,890 recordings in the Speech Commands v0.02 ten-command test
set \citep{speechcommands} are each queried for \emph{yes, no, up,
down, left, right, on, off, stop}, and \emph{go}. The 408 unknown and
408 silence recordings are negatives for all ten targets. We fixed
the LibriSpeech queries before inspecting transcripts or posteriors.
We combined these ten words with the first 100 lowercase alphabetic
entries in Peter Norvig's word-frequency list, in file
order.\footnote{\url{https://norvig.com/ngrams/count_1w.txt}}
Three words occur in both lists, leaving 107 distinct queries.
A match spans a whole word, including at the start or end of an
utterance.

\paragraph{Calibrated baselines.}
Each rule proposes retained sets from the input posteriors. We
evaluate each set with Eq.~\eqref{eq:3} and choose the one with the
fewest frames within the input's budget. The full sequence is always
a candidate.

\begin{itemize}
    \item \emph{Blank Collapse} \citep{jung-etal-2023}. We test every
    distinct blank-probability cutoff. For each cutoff we remove leading
    and trailing blank runs and keep the last frame of each interior
    blank run.
    \item \emph{Spike Window Decoding (SWD)} \citep{zhang-etal-2025}.
    A frame whose most probable symbol is nonblank serves as a window
    center. We test left, right, and symmetric windows at every
    distinct radius.
    \item \emph{Keep-Only-One (KOO)} \citep{zhuang-etal-2026}. For
    each run with a common nonblank argmax, we retain the original
    frame with the highest or lowest posterior for the run label.
    Each choice is paired with either keeping every greedy blank frame
    or keeping the most probable blank frame per blank run.
\end{itemize}

The expanded window/run baseline also tests SWD centers whose blank
probability is at most $0.5$, $0.8$, $0.9$, $0.95$, $0.99$, or $0.999$,
and a sweep over all blank cutoffs without a window. It expands the
KOO candidates by adding windows or by restoring frames in descending
order of $1-\max_x p_t(x)$, where $x$ ranges over all frame symbols
including blank. We choose the smallest feasible set in this expanded
family separately for each input.

\paragraph{Static rankings.}
Three rankings start from a set of frames that reproduces the full
greedy transcript. For each nonblank run of the greedy path, we keep
the frame with the highest posterior for its label. If successive
output symbols are identical, we also keep the frame with the highest
blank probability in the intervening blank run. We then add frames in
descending order of posterior entropy, nonblank probability, or
single-frame deletion cost. The fourth ranking starts empty and uses
the same deletion cost. This cost is the increment in Eq.~\eqref{eq:4}
for deleting the frame from the full sequence. For each fixed ranking,
we take the shortest prefix that, together with any initial frames,
satisfies the budget. \emph{Best static} picks the smallest feasible
set across the four rankings for that input.

\subsection{Frame removal}
\label{app:budgets}

\paragraph{Individual benchmarks.}
Table~\ref{tab:ocr-split-detail} separates the pooled OCR rows in
Table~\ref{tab:1}. Among the 4,248 word images on the five
PP-OCRv3 splits beyond IIIT5K, all four images for which backward
greedy retained an extra frame came from SVTP. On the 935 OpenCV CRNN
images, the only extra frame came from CUTE80. On Speech Commands,
backward greedy retained 80,948 frames and exact DP retained 80,929.
The difference amounts to one frame on each of 19 recordings. A further
439 recordings required all 49 input frames.

\begin{table*}[t]
\centering\small
\setlength{\tabcolsep}{4pt}
\begin{tabular}{@{}lrrrrrrrr@{}}
\toprule
Split & Images & Input frames & Blank Collapse & SWD & KOO & Best static & Greedy & DP \\
\midrule
\multicolumn{9}{@{}l}{\emph{PP-OCRv3}} \\
IIIT5K & 3,000 & 48,404 & 41.90 & 52.37 & 26.20 & 63.70 & 63.80 & 63.80 \\
SVT & 647 & 12,609 & 45.29 & 58.39 & 31.73 & 66.35 & 66.77 & 66.77 \\
IC13-857 & 857 & 18,585 & 48.92 & 61.88 & 36.13 & 69.67 & 69.93 & 69.93 \\
IC15-1811 & 1,811 & 25,112 & 35.21 & 45.56 & 19.65 & 55.12 & 55.44 & 55.44 \\
SVTP & 645 & 9,210 & 33.85 & 43.34 & 19.32 & 54.14 & 54.36 & 54.41 \\
CUTE80 & 288 & 4,103 & 34.37 & 47.77 & 20.91 & 56.03 & 56.18 & 56.18 \\
\midrule
\multicolumn{9}{@{}l}{\emph{OpenCV CRNN}} \\
SVT & 647 & 15,528 & 53.00 & 62.95 & 46.81 & 71.60 & 71.76 & 71.76 \\
CUTE80 & 288 & 6,912 & 49.15 & 53.17 & 38.14 & 63.61 & 64.16 & 64.18 \\
\bottomrule
\end{tabular}
\caption{Frames removed (\%) on each OCR split at a budget of $0.05$ per image. Each rate is pooled over all input frames in its row.}
\label{tab:ocr-split-detail}
\end{table*}

\paragraph{Static scores and budgets.}
Table~\ref{tab:static-detail} compares the four static rankings on the
69,619 input frames from the five PP-OCRv3 splits beyond IIIT5K. Among the three rules with identical starting
frames, single-frame deletion cost gives the highest removal rate.
On IIIT5K, inserting one frame at a time from the greedy transcript
representatives retains 17,526 frames. Backward greedy retains 17,524
and exact DP retains 17,523. Table~\ref{tab:budget-detail} varies the
budget on the five pooled OCR splits. From $0.01$ to $0.25$, the
removal rates of backward greedy and DP differ by at most 0.02
percentage points at the reported precision.

\begin{table}[t]
\centering\small
\setlength{\tabcolsep}{3pt}
\begin{tabular}{@{}lrr@{}}
\toprule
Selection rule & Retained & Deleted (\%)\\
\midrule
Seeded, posterior entropy & 27,674 & 60.25\\
Seeded, nonblank probability & 27,752 & 60.14\\
Seeded, initial deletion loss & 27,214 & 60.91\\
Unseeded, initial deletion loss & 27,904 & 59.92\\
Best static rule per image & 27,178 & 60.96\\
Backward greedy & 26,970 & 61.26\\
Exact DP & 26,966 & 61.27\\
\bottomrule
\end{tabular}
\caption{Retained frames and removal rates on the five pooled PP-OCRv3 splits (69,619 input frames, budget $0.05$). Seeded rules start from greedy transcript representatives.}
\label{tab:static-detail}
\end{table}

\begin{table}[t]
\centering\small
\setlength{\tabcolsep}{3pt}
\begin{tabular}{@{}lrrrr@{}}
\toprule
Budget & \shortstack[r]{Window/\\run} & \shortstack[r]{Best\\static} & \shortstack[r]{Backward\\greedy} & \shortstack[r]{Exact\\DP}\\
\midrule
0.01  & 48.06 & 53.09 & 53.46 & 53.48\\
0.025 & 54.99 & 58.70 & 59.07 & 59.07\\
0.05  & 57.63 & 60.96 & 61.26 & 61.27\\
0.1   & 59.23 & 62.43 & 62.64 & 62.65\\
0.25  & 60.67 & 63.97 & 64.03 & 64.04\\
\bottomrule
\end{tabular}
\caption{Frames removed (\%) on the same five OCR splits as the per-image distortion budget varies.}
\label{tab:budget-detail}
\end{table}

\subsection{Decision agreement}
\label{app:decisions}

\paragraph{Keyword spotting.}
On Speech Commands at threshold $0.90$, 188 of the 4,074 labeled
positive queries required fallback, compared with two of the 44,826
negative queries. These 190 fallbacks covered all 58 raw decision
flips. Against human labels the full model recorded 943 true positives
and three false positives, yielding 23.15\% recall.
Table~\ref{tab:keyword-thresholds} varies the threshold while keeping
the retained frames fixed. Lower thresholds increase recall, while
the number of fallbacks depends on how many compressed probabilities
fall close to each threshold. All five thresholds recover every
full-frame decision after fallback.

\begin{table}[t]
\centering\small
\setlength{\tabcolsep}{3.7pt}
\begin{tabular}{@{}rrrrr@{}}
\toprule
Threshold & True pos. & False pos. & Raw flips & Fallbacks\\
\midrule
0.10 & 1,878 & 62 & 4 & 222 \\
0.30 & 1,597 & 28 & 9 & 87 \\
0.50 & 1,403 & 19 & 12 & 81 \\
0.70 & 1,218 & 12 & 14 & 62 \\
0.90 & 943 & 3 & 58 & 190 \\
\bottomrule
\end{tabular}
\caption{Thresholds on 48,900 Speech Commands queries. True and false positives use human labels. Raw flips compare compressed and full-frame decisions before fallback.}
\label{tab:keyword-thresholds}
\end{table}

\paragraph{Lexicon recognition.}
On SVT, the 647 annotated boxes come from 249 scenes. Their official
scene lexicons contain 37--64 distinct words after case normalization
and deduplication. With OpenCV CRNN, 639 crops passed the winner
check in Eq.~\eqref{eq:14} immediately. Of the remaining eight, four
had changed winners. Restoring 30 frames in total certified all winners
and left 71.56\% of frames removed. The \texttt{HOSPITAL} crop in
Section~\ref{sec:6.3} required only 10 of its 24 frames after repair,
up from seven in the initial selection. With PP-OCRv3, two winners
changed and five crops needed restoration. Adding 21 frames sufficed
for all 647 crops, with 66.72\% of frames removed.

On IIIT5K, each of the 3,000 word images uses its official 50-word
lexicon. The winner check requested restoration on 30 images, including
all three whose winner had changed. Adding 91 frames certified all
winners and left 63.61\% of frames removed. In a separate evaluation
on the same initial selections, we restored frames until
Eq.~\eqref{eq:13} certified a conditional total variation distance
of at most $0.05$. The bound initially exceeded the tolerance on 154
images. Direct comparison of the normalized word scores showed that
only four actually exceeded it. The certificate requested 612 restored
frames across the 154 images, leaving 62.53\% of frames removed.

\subsection{Decoding time}
\label{app:timing}

\subsubsection{Repeated keyword queries}
\label{app:batch}

Each schedule in Section~\ref{sec:6.4} answers the same 12,840 queries
by testing 107 distinct keywords on each of 120 LibriSpeech
\textit{test-clean} recordings. We shuffle the keywords once with seed 171729, then present
them in one, four, or eight batches. Each recording--keyword pair
is evaluated once per schedule. Both methods use the same exact batched
decoder and rebuild the query plan for each batch. The compressed method
reuses the retained frame set $S$ and its distortion $d(S)$ across
batches. The full posteriors remain in memory for fallback.

We time a single-threaded C++17 implementation compiled with GCC~14.2
on one pinned logical core of an Intel Xeon Platinum 8573C. All
calculations use double precision. Queries within an additional
$10^{-10}$ of the certificate boundary fall back to the full frames.
Across all three schedules, batched probabilities match the scalar
implementation on the corresponding full or retained frames.

Table~\ref{tab:3} compares three timings that start from precomputed
posteriors. The first uses all frames. The second starts with $S$ and
$d(S)$ already stored. The third includes computing them once per
recording. After three warm-up rounds, we interleave all nine
schedule--method combinations in each of 51 timed rounds, randomizing
their order with seed 283071. Each trial includes query preparation,
decoding, certification, and any fallback applicable to that method.
We report median elapsed times. For speedup, we take the full-frame to
compressed time ratio within each round and then report its median.
With $S$ and $d(S)$ stored, the paired online speedup ranges from
$2.53\times$ to $2.82\times$.

\begin{table}[tbp]
\centering
\footnotesize
\setlength{\tabcolsep}{3.3pt}
\begin{tabular}{@{}rrrrr@{}}
\toprule
Batches & \shortstack[r]{Full\\frames} & \shortstack[r]{$S,d(S)$\\stored} &
\shortstack[r]{With\\selection} & \shortstack[r]{Speedup with\\selection} \\
\midrule
1 &  8.81 & 3.15 & 10.52 & $0.87\times$ \\
4 & 12.51 & 4.56 & 11.82 & $1.07\times$ \\
8 & 17.04 & 6.60 & 14.06 & $1.22\times$ \\
\bottomrule
\end{tabular}
\caption{Median elapsed time (ms) for all 12,840 keyword queries and
median paired speedup over 51 trials.}
\label{tab:3}
\end{table}

\subsubsection{Single-pass decoding}
\label{app:pipeline}

On one AMD EPYC 9V74 CPU core, we time a single recognition pass from
an in-memory RGB image or 16\,kHz mono waveform to the top transcript.
Each method reruns preprocessing, the ONNX encoder, postprocessing,
and beam search, with frame selection included for the pruning methods.
The beam width is eight. Each frame expands the eight most probable
nonblank symbols, using acoustic scores alone. Model loading, disk I/O,
and media decoding take place before timing. We run one warm-up pass
and five timed passes per method. Table~\ref{tab:pipeline-detail}
reports median times for the full set of images or recordings.
The backend includes frame selection, beam search, and their interface.

\begin{table}[tbp]
\centering
\small
\setlength{\tabcolsep}{2.5pt}
\begin{tabular}{@{}lrrrr@{}}
\toprule
Method & Encoder & Backend & Total & Speedup \\
\midrule
\multicolumn{5}{@{}l}{\emph{256 word images}} \\
Full   & 1,760.83 & 47.29 & 1,865.63 & $1.0000\times$ \\
Blank  & 1,750.01 & 31.31 & 1,844.21 & $1.0116\times$ \\
Greedy & 1,783.01 & 26.90 & 1,873.03 & $0.9960\times$ \\
\midrule
\multicolumn{5}{@{}l}{\emph{24 short recordings}} \\
Full   & 12,081.00 & 53.68 & 12,144.59 & $1.0000\times$ \\
Blank  & 12,171.71 & 34.69 & 12,216.65 & $0.9941\times$ \\
Greedy & 12,139.17 & 23.10 & 12,171.58 & $0.9978\times$ \\
\bottomrule
\end{tabular}
\caption{Single-pass recognition times (ms) and speedup over full frames.
Blank and Greedy denote calibrated Blank Collapse and backward greedy.}
\label{tab:pipeline-detail}
\end{table}

\subsubsection{External language model}
\label{app:lm}

We decode the same 120 LibriSpeech \textit{test-clean} recordings
(1,595 reference words) with pyctcdecode~0.5.0 \citep{pyctcdecode},
KenLM~0.3.0 \citep{kenlm}, and the official pruned LibriSpeech word
trigram model \citep{ls-lm}. The beam width is 100. Weight zero uses
the acoustic model alone. For each positive language model weight,
the word insertion bonus is 1.5. Table~\ref{tab:lm-outputs} compares
each compressed transcript with the full-frame output at the same weight
and measures word errors against the reference.

\begin{table}[tbp]
\centering
\footnotesize
\setlength{\tabcolsep}{2pt}
\begin{tabular}{@{}rrrrrrr@{}}
\toprule
 & \multicolumn{2}{c}{Full frames}
 & \multicolumn{2}{c}{Blank Collapse}
 & \multicolumn{2}{c}{Backward greedy} \\
\cmidrule(lr){2-3}\cmidrule(lr){4-5}\cmidrule(l){6-7}
Weight & Errors & Same & Errors & Same & Errors & Same \\
\midrule
0   & 140 & 120 & 140 & 120 & 140 & 120 \\
0.2 & 129 & 120 & 129 & 119 & 129 & 120 \\
0.5 & 122 & 120 & 128 & 115 & 123 & 118 \\
0.8 & 120 & 120 & 123 & 116 & 123 & 116 \\
\bottomrule
\end{tabular}
\caption{Word errors over 1,595 reference words and top transcripts
matching full-frame decoding over 120 recordings at each weight.}
\label{tab:lm-outputs}
\end{table}

At the default weight of $0.5$, backward greedy matches 118 of 120
full-frame transcripts. Its 123 word errors give a word error rate of
7.71\%, compared with 7.65\% for the 122 full-frame errors. For this
weight, Table~\ref{tab:lm-timing} reports the median of five timed runs
on all 120 recordings. Timing starts from the precomputed acoustic
posteriors and includes selection and beam search.

\begin{table}[htbp]
\centering
\small
\setlength{\tabcolsep}{3pt}
\begin{tabular}{@{}lrr@{}}
\toprule
Method & Total (ms) & Speedup \\
\midrule
Full frames               & 699.85 & $1.00\times$ \\
Calibrated Blank Collapse & 573.75 & $1.22\times$ \\
Backward greedy           & 454.63 & $1.54\times$ \\
\bottomrule
\end{tabular}
\caption{Median selection and decoding time for 120 recordings
with the external trigram model at weight $0.5$.}
\label{tab:lm-timing}
\end{table}

\end{document}